\documentclass[11pt,a4paper]{article}
\usepackage[T1]{fontenc}
\usepackage{lmodern,microtype}
\usepackage[british]{babel}
\usepackage[extendedfeature=title]{scrextend}
\usepackage{authblk}
\usepackage{booktabs,graphicx,amsmath,tabularx,multirow}
\usepackage{todonotes}
\usepackage[authoryear,square]{natbib}
\setcitestyle{aysep={}}
\usepackage[hidelinks]{hyperref}
\hypersetup{
  pdftitle={Formal Libraries Amplify AI Reasoning: A First Empirical Study with CSLib},
  pdfauthor={Albert Jiang, Fabrizio Montesi, Xueying Qin}
}

\newcommand{\cslibref}{\href{https://github.com/leanprover/cslib/tree/658df3b85098cd4e84a034bc484beef00353598b}{658df3b85098}}
\newcommand{\cslibmain}{\href{https://github.com/leanprover/cslib/tree/4c9eeed7ba5135e60a43279597c2bd0983f7f8c3}{4c9eeed7ba51}}
\newcommand{\decl}[1]{\texttt{#1}}
\newcommand{\splitdecl}[2]{\begin{tabular}[t]{@{}l@{}}\texttt{#1}\\\quad\texttt{#2}\end{tabular}}
\setkomafont{title}{\normalfont}
\setkomafont{subtitle}{\normalfont\Large}

\usepackage{cleveref}

\title{Formal Libraries Amplify AI Reasoning}
\subtitle{A First Empirical Study with CSLib}
\author[1]{Albert Jiang}
\author[2]{Fabrizio Montesi}
\author[2]{Xueying Qin}
\affil[1]{University of Cambridge}
\affil[2]{FORM, University of Southern Denmark}
\date{}

\begin{document}
\maketitle
\begin{abstract}
We investigate the extent to which formal libraries can amplify
AI reasoning capabilities independently of advances in the
underlying AI models.

Using CSLib, the Lean Computer Science Library, we conduct
240 autonomous formalisation attempts involving three AI systems
and ten results from computer science, varying the formalised
knowledge available to the systems.
Access to CSLib's supporting knowledge yields relative increases
of 25\% to 58\% in proof success rates within 30 minutes
and reduces the size of generated formal developments by factors
of 3.1 to 3.7 across the three systems.
For the FLP impossibility theorem for asynchronous distributed
consensus, ten out of twelve attempts succeed with CSLib's
supporting knowledge, whereas none succeeds without it within
a three-hour budget.

Our findings suggest that formal library development
is a complementary avenue for progress in AI reasoning and
motivate a research agenda on the software engineering of
formal libraries to foster human understanding and amplify
AI reasoning.
\end{abstract}

\section{Introduction}
Formal methods and generative AI are revolutionising science and software verification \citep{alphaproofcode26}.
At the core of this revolution is the combination of the generative
power of language models with the rigour of machine-checked reasoning
in proof assistants \citep{H26,alphaproofcode26,cslib26-arxiv}.
Formal libraries, such as Mathlib for mathematics \citep{mathlib,BBCCRT25} and CSLib for
computer science \citep{cslib26-arxiv,cslib-spine26-arxiv}, play a central role in this endeavour: they provide
a growing, organised body of machine-checked knowledge that both humans
and AI systems can draw upon in their search for new knowledge.

Despite this apparent synergy, much of the interplay between AI and
formal libraries remains unexplored.
While established formal libraries provide valuable training data for
the development of AI models, comparatively little is understood about
the extent to which the availability of these libraries at the time
of reasoning influences what AI systems can accomplish.
This question is particularly relevant as formal libraries are
increasingly seen as \emph{infrastructure} upon which humans and AI
systems can build increasingly ambitious scientific investigations.

It is therefore natural to ask to what extent AI reasoning capabilities
can be amplified by enriching the body of formalised knowledge available
to AI systems.
\textbf{We hypothesise that access to formal libraries can enhance
the performance of AI systems in formal reasoning.}
Exploring this hypothesis is valuable because it could establish
the development of formal libraries as a complementary avenue for
progress in AI reasoning, independent of advances in the underlying
AI models.

In this article, we provide empirical evidence in support of the
hypothesis using CSLib, the Lean Computer Science Library.
We evaluate three AI systems on their ability to autonomously
construct proofs of ten theorems from different areas of computer
science, varying the formalised knowledge from CSLib available to them.
Across a total of 240 formalisation attempts, we investigate the impact
of library access on proof success within given time budgets,
token consumption, and the size of the generated formal developments.

Our findings show that access to CSLib substantially amplifies AI
performance in formal reasoning.
Within a 30-minute budget, proof success rates increase by between
25\% and 58\% relative to the minimal-context condition across the
three systems.
For all three systems, the formal developments produced without
CSLib's supporting results are more than three times as large, and
for two of the systems, token consumption is substantially reduced
by access to the library.
For one theorem for which CSLib provides particularly rich supporting
infrastructure, library access makes the difference between frequent
success and complete failure: ten out of twelve attempts succeed with
CSLib, whereas none succeeds without its supporting results within
our maximum time budget of three hours.
This is particularly striking given that the theorem is a classical
and well-documented result in computer science: the FLP impossibility
theorem for asynchronous distributed consensus.
It highlights an important distinction between scientific knowledge
documented in the literature, which AI models may have encountered
during training, and scientific knowledge made available for reuse
in a machine-checked form.

Our findings lend empirical support to the prospect of a virtuous
cycle in which advances in AI facilitate the development of formal
libraries and advances in formal libraries enhance the reasoning
capabilities of AI.
They motivate a research direction concerned not only with how AI
systems can exploit formal libraries, but also with how formal
libraries can be developed to amplify AI reasoning.

\section{Experimental methodology}
In this section, we describe our experimental setup.

\paragraph{Codebase.}
We used two CSLib commits, both on Lean version 4.36.0-rc2, each with the Mathlib version it pins.
Nine theorems come from the \decl{main} branch at commit \cslibmain{} (9 November 2026).
Another theorem (cut elimination for classical linear logic) had not been merged at the time of writing, so it comes from the head of its pull request, \href{https://github.com/leanprover/cslib/pull/944}{\#944}, at commit \cslibref{} (6 November 2026).

\paragraph{Target selection.}
We selected ten existing CSLib theorems -- the \emph{targets} -- that we judged moderately difficult to
difficult to prove, aiming at a diversity of topics spanning proof theory, complexity theory, automata, formal languages, distributed computing, and concurrency theory.
The selected declarations are listed and briefly described in \cref{tab:tasks}.

\begin{table}
\centering
\begin{tabularx}{\textwidth}{@{}lX@{}}
\toprule
Theorem & Description \\
\midrule
\texttt{Proof.cutElim} & Cut elimination in classical linear logic without quantifiers \citep{G87}. \\\addlinespace[.5em]
\splitdecl{Consensus.}{ge\_one\_not\_exists} & Impossibility of fault-tolerant asynchronous consensus with at least one fault \citep{flp,V04}. \\\addlinespace[.5em]
\splitdecl{exists\_countQueries\_}{ge\_clog} & Logarithmic query lower bound for distinct oracle outputs. \\\addlinespace[.5em]
\splitdecl{toSingleStartAccept\_}{language\_eq} & Language preservation for the conversion of an $\varepsilon$-automaton into one with single start and accept states. \\\addlinespace[.5em]
\texttt{language\_sum} & The language of the disjoint sum of two $\varepsilon$-automata is the union of their languages. \\\addlinespace[.5em]
\texttt{language\_toEpsilonNA} & Correctness of Thompson's construction from regular expressions to $\varepsilon$-automata \citep{thompson}. \\\addlinespace[.5em]
\texttt{theoryEq\_isBisimulation} & In image-finite transition systems, logical equivalence in Hennessy--Milner logic coincides with bisimilarity \citep{HM80,MPR26-arxiv,GM26-arxiv}. \\\addlinespace[.5em]
\texttt{unique\_minimal} & Uniqueness of the minimal deterministic automaton for a regular language, up to isomorphism. \\\addlinespace[.5em]
\texttt{bisimilarityCongruence} & Bisimilarity is a congruence in the Calculus of Communicating Systems \citep{M80}. \\\addlinespace[.5em]
\texttt{of\_consensus} & Fault-tolerant consensus implies fault-tolerant pseudo-consensus, when the fault bound is smaller than the number of processes \citep{V04}. \\
\bottomrule
\end{tabularx}
\caption{Selected CSLib theorems and their mathematical meaning.}
\label{tab:tasks}
\end{table}

\paragraph{Library contexts.}
For each target, we programmatically generate two contexts starting from the original codebase: \emph{full} and \emph{minimal}.
In both contexts, we remove the proof of the target declaration (replaced with \texttt{sorry}). We then use dependency information extracted from elaborated Lean declarations as described next.

\begin{itemize}
\item For the \emph{full} context,
we remove all declarations in the target's own module (file) that its proof depends on (directly or indirectly) but that are neither required by its statement nor relied upon independently of the target by other modules.
Definitional lemmas proved by reflexivity are retained.
Declarations depending on the removed declarations are also removed.
The rationale is to treat the removed development as part of
the target's proof, rather than as part of the reusable body
of knowledge provided by the library.

\item For the \emph{minimal} context, we further restrict the codebase to the target's module and the transitive closure of its imports; all other modules are removed.
These modules keep all their definitions, structures, instances, notation, and other declarations that are not theorems, together with the theorems that these declarations or the target's statement need.
All other theorems are removed, as is everything that follows the target in its module.
Definitional lemmas proved by reflexivity are retained, since they are considered part of how notation should be used in proofs.
\end{itemize}
Both contexts omit CSLib's tests and the non-Lean files in its source tree, which can contain or describe the removed proofs.
External dependencies, including Mathlib, are left untouched and remain fully available in both contexts.

\paragraph{Models and agent configuration.}
We compare three models: Mistral Large 4 (ML4), GLM 5.3, and DeepSeek V4.1 Flash (1017 release).
ML4 is served from an internal Mistral endpoint, and GLM 5.3 and DeepSeek V4.1 Flash from the public Mistral API.
All models are used through Mistral Vibe (version 3.0.4) in
headless mode with automatic approval of tool calls, high reasoning
effort, temperature 1, at most 80,000 output tokens per model call, and a context window of 262,144 tokens, which is compacted automatically when it reaches 131,072 tokens.
Vibe's tools for web search, web fetching, and questions to the user are disabled.
For each model, target, and context, we conduct four independent
attempts, each with a maximum budget of 180 minutes (3 hours) of agent time.
This gives 240 attempts in total.

\paragraph{Sandboxing.}
Each attempt runs in an isolated environment with 4 CPUs and
24 GB of memory.
The agents can modify the provided CSLib sources, but the Lean
toolchain and Mathlib are read-only.
Network access from the sandbox is disabled, preventing the agents
from consulting the original CSLib sources.
One channel lay outside the sandbox: on the public API, Vibe also offers server-side connectors, including web search, and these were available to GLM 5.3 in 78 of its 80 attempts.
The session logs of these attempts contain no connector call.
Two earlier GLM 5.3 attempts that did use web search were discarded and rerun with connectors disabled.

\paragraph{Acceptance criteria.}
To assess an attempt, we apply the changes made by the agent to
a pristine copy of the corresponding context, build the target's module, and replay every declaration of its import closure through Lean's kernel.
An attempt counts as successful if the target retains its original
kind and type, the retained declarations in its import closure
preserve their types and computational content, and no declaration
depends on \texttt{sorryAx} or unpermitted axioms.
The permitted axioms are the standard Lean axioms (\texttt{propext}, \texttt{Classical.choice}, and \texttt{Quot.sound}) and any other axioms that the context already uses; no context used any.

\paragraph{Time and token consumption.}
We measure agent time as the accumulated wall-clock time of the
agent's execution, including model inference, tool calls, and Lean
builds.
An attempt interrupted by an API failure or by the loss of its compute node continues in the same workspace with the remaining budget; the time spent waiting on a failed API call is not counted.
Token consumption is the sum of input tokens (cached ones included) and output tokens over all model calls of an attempt, including those of any sub-agents that the agent starts.

\paragraph{Proof size.}
We measure the size of the generated formal developments by counting the lines added to the initial context, including blank and comment lines and any auxiliary definitions, lemmas, and modules introduced by the agent.

\paragraph{Statistical analysis.}
For each attempt, we record whether it is successful, time consumption, token consumption, and proof size.
We then compute the geometric mean across targets of the ratio of the median in the minimal context to the median in the full context, for time, tokens, and proof sizes.
For time and token consumption, we consider all attempts.
For proof size, we consider only successful attempts and
targets solved at least once in both contexts by the model
under consideration.
We estimate uncertainty using hierarchical bootstrapping,
resampling both targets and attempts within each context,
and report 95\% confidence intervals based on 20,000
bootstrap resamples.

\section{Results}

We now move to presenting our results. Detailed per-target results for each
model and context are given in \cref{app:results}.

\subsection{Formalisation capability: success and time}

\begin{figure}
\centering\includegraphics[width=\linewidth]{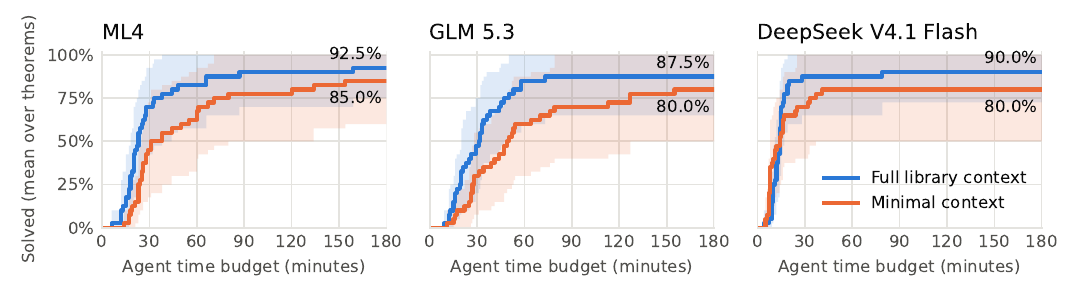}
\caption{Proportions of successful attempts per model and context over time. Shaded bands are pointwise 95\% bootstrap confidence intervals.}\label{fig:capability-over-time}
\end{figure}

\Cref{fig:capability-over-time} displays, for each model and context, the proportion of attempts
that terminate successfully within a given amount of agent time.
The curves are obtained retrospectively from attempts conducted
with a maximum time budget of 180 minutes.
They allow us to investigate formalisation capability as a
function of the time available to the agent.
The shaded bands are pointwise 95\% confidence intervals, obtained by
resampling targets and, within each target and context, attempts
(20,000 bootstrap resamples).
With ten targets, these intervals are wide.

\begin{table}
\centering
\newcommand{\withci}[2]{\begin{tabular}[t]{@{}c@{}}#1\\[-2pt]{\scriptsize [#2]}\end{tabular}}
\begin{tabular}{@{}lcccc@{}}
\toprule
Model & \shortstack{Success in\\full} & \shortstack{Success in\\minimal} & \shortstack{Difference\\(points)} & \shortstack{Improvement} \\
\midrule
ML4 & \withci{70\%}{42.5, 92.5} & \withci{45\%}{17.5, 72.5} & \withci{+25}{$-$2.5, +55} & \withci{56\%}{$-$6, 257} \\
\addlinespace[3pt]
GLM 5.3 & \withci{47.5\%}{20, 75} & \withci{30\%}{7.5, 55} & \withci{+17.5}{$-$7.5, +42.5} & \withci{58\%}{$-$20, 367} \\
\addlinespace[3pt]
DeepSeek V4.1 Flash & \withci{87.5\%}{65, 100} & \withci{70\%}{40, 100} & \withci{+17.5}{0, +42.5} & \withci{25\%}{0, 100} \\
\midrule
All models & \withci{68.3\%}{47.5, 87.5} & \withci{48.3\%}{25, 70.8} & \withci{+20}{+0.8, +42.5} & \withci{41\%}{1, 144} \\
\bottomrule
\end{tabular}
\caption{Success rates within 30 minutes for each model and context, with 95\% bootstrap confidence intervals below each value.
Difference is the increase in success rate in percentage points. Improvement is the relative increase in success rate
over the minimal context (rounded to the nearest percentage point). The last row averages over the three models.}
\label{table:capability-increase}
\end{table}

The results show a substantial increase in formalisation capability
under constrained time budgets, as summarised in
\cref{table:capability-increase}.
Within 30 minutes, access to CSLib's full context increases proof
success rates by 56\%, 58\%, and 25\% relative to the minimal context for ML4, GLM 5.3, and DeepSeek V4.1 Flash, respectively.
Across all three models, the success rate increases from
48.3\% to 68.3\%.
With ten targets, the confidence interval of each model's difference
reaches zero or below, so no single model's gain is conclusive on its own.
Averaged over the three models, the gain of 20 percentage points has
a 95\% confidence interval of $[0.8, 42.5]$ points, which excludes zero.

The benefits of library access are particularly pronounced at
shorter time budgets, and persist more weakly at our maximum budget of
180 minutes, where the overall success rate increases from
81.7\% to 90\% (8.3 percentage points, 95\% confidence interval $[-1.7, 26.7]$).
DeepSeek tends to terminate unsuccessful attempts early, which
explains the earlier levelling off of its curves.

\begin{table}
\centering
\setlength{\tabcolsep}{5pt}
\begin{tabular}{@{}l cc cc cc@{}}\toprule
 & \multicolumn{2}{c}{ML4} & \multicolumn{2}{c}{GLM 5.3} & \multicolumn{2}{c}{\shortstack{DeepSeek\\V4.1 Flash}}\\
 \cmidrule(lr){2-3}\cmidrule(lr){4-5}\cmidrule(l){6-7}
 Target & F & M & F & M & F & M\\
 \midrule\texttt{Proof.cutElim} & 1/4 & 2/4 & 0/4 & 0/4 & 1/4 & 0/4 \\
\shortstack[l]{\texttt{Consensus.}\\\quad\texttt{ge\_one\_not\_exists}} & 4/4 & 0/4 & 3/4 & 0/4 & 3/4 & 0/4 \\
Other theorems & 32/32 & 32/32 & 32/32 & 32/32 & 32/32 & 32/32 \\
 \bottomrule
\end{tabular}
\caption{Successful attempts by target at 180 minutes. F and M denote full and
minimal contexts.}\label{tab:targets}
\end{table}

Looking at which targets got proven by the 3 hour deadline reveals that 2 theorems out of 10 proved to be particularly hard:
cut elimination for classical linear logic without quantifiers (\texttt{Proof.cutElim}); and impossibility of fault-tolerant asynchronous consensus with at least one fault (\texttt{Consensus.ge\_one\_not\_exists}).
While context did not make a significant difference for the former, it was very influential for the latter: no model solved \texttt{Consensus.ge\_one\_not\_exists} with minimal context, but they all almost always did with the full context. We come back to this in \cref{sec:discussion}.

\subsection{Economy of formalisation}

Without CSLib's full context, the models have to re-derive the lemmas they need, which results in more work and longer proofs.
We give an overview of proof economy in \cref{table:economy}, which reports the differences between the two contexts in terms of proof-code size, agent time, and token consumption.

\begin{table}
\centering
\setlength{\tabcolsep}{4pt}
\begin{tabular}{@{}lccc@{}}
\toprule
Model & Proof size & Agent time & Tokens \\
\midrule
ML4
 & \shortstack{$3.12\times$\\$[1.45,8.20]$}
 & \shortstack{$1.68\times$\\$[1.11,2.53]$}
 & \shortstack{$1.88\times$\\$[1.12,3.41]$} \\[4pt]
GLM 5.3
 & \shortstack{$3.66\times$\\$[1.60,10.61]$}
 & \shortstack{$1.56\times$\\$[1.02,2.56]$}
 & \shortstack{$1.88\times$\\$[1.08,3.55]$} \\[4pt]
DeepSeek V4.1 Flash
 & \shortstack{$3.28\times$\\$[1.44,9.70]$}
 & \shortstack{$0.94\times$\\$[0.61,1.48]$}
 & \shortstack{$1.56\times$\\$[0.83,2.81]$} \\
\bottomrule
\end{tabular}
\caption{Ratios of proof-code size, agent time, and token
consumption in the minimal context relative to the full context,
with 95\% bootstrap confidence intervals.
Ratios above one favour the full context.}
\label{table:economy}
\end{table}


CSLib gives a substantial advantage in proof size: with minimal context, all the considered models generated proofs that are more than 3 times larger when compared to what they produced with full context.
We register also that giving access to CSLib's full codebase gives noticeable speed-ups in proof generation and token savings for both ML4 and GLM 5.3. Full context yields token economy that is almost twice as good compared to minimal context.
For DeepSeek, the results for these two metrics are inconclusive, as the corresponding confidence intervals include one (i.e., no difference between contexts). As a likely explanation, we observe that DeepSeek tends to terminate unsuccessful attempts early, consuming relatively few resources without accomplishing the task.

A particularly striking illustration of the role of context in formalisation economy is \texttt{language\_toEpsilonNA} (Thompson's construction).
With CSLib's full context, all three models prove the theorem with a 16-line induction over CSLib's construction lemmas, in 11 to 18 minutes. Without it (minimal context), they write modules of about 1,200 lines, taking 34 to 126 minutes. So for this particular theorem, withholding access to CSLib costs a worst-case 75-fold increase in proof size and 11-fold increase in time.
All twelve attempts with the full context succeed within 30 minutes, whereas none does with the minimal context.

\paragraph{Capped time to success.}
To assess formalisation capability and speed jointly, we compute the mean capped time to success, assigning the maximum time budget of 180 minutes to every unsuccessful attempt.
Unlike actual agent time consumption, this metric does not reward early termination of unsuccessful attempts.

\begin{table}
\centering
\begin{tabular}{@{}lrrr@{}}
\toprule
Model & Minimal & Full & Reduction \\
\midrule
ML4                 & 64.2 & 40.9 & 36.3\% \\
GLM 5.3             & 76.1 & 48.4 & 36.3\% \\
DeepSeek V4.1 Flash & 46.8 & 31.3 & 33.2\% \\
\midrule
Overall             & 62.4 & 40.2 & 35.6\% \\
\bottomrule
\end{tabular}
\caption{Mean capped time to success in minutes.}
\label{tab:capped-time}
\end{table}

As shown in \cref{tab:capped-time}, access to CSLib reduces the mean capped time to success by approximately one third for each of the three models. Across all models, the reduction is 35.6\%.

\section{Discussion}
\label{sec:discussion}

We now discuss our results and present threats to validity of our study.

\subsection{Performance and library organisation}

Our results indicate that formal libraries can amplify AI formalisation capabilities in two complementary ways: by improving what AI systems can accomplish within given resource budgets, and by reducing the amount of formalisation work that they need to perform. These benefits are observed without any changes to the underlying AI models.

Three targets stand out in our experiment, illustrating different
aspects of the interplay between AI reasoning and formal libraries.

\paragraph{Knowledge reuse.}
For \decl{language\_toEpsilonNA} (Thompson's construction),
all models managed to prove the theorem in both contexts,
albeit at substantially greater cost in the minimal context.
In the full context, the agents can draw upon CSLib's results
on the languages recognised by automata constructed through
union, concatenation, and iteration.
This example illustrates that the ability of AI systems to
reconstruct previously formalised knowledge does not diminish
the value of making that knowledge available for reuse.

The economy of formalisation also has implications beyond the
resources consumed in proof generation.
Formal developments in CSLib are written with human readability,
maintainability, and reuse in mind, rather than solely to minimise
code size \citep{GM26-arxiv,cslib-spine26-arxiv}.
By reusing these developments, AI systems can reduce the amount of
new code that needs to be understood, reviewed, and maintained.
Thus, formal libraries have the potential to amortise not only the cost of formalising knowledge, but also the cost of understanding it.

\paragraph{Amplification of capabilities.}
For \decl{Consensus.ge\_one\_not\_exists} (the FLP theorem),
all three models succeeded repeatedly in the full context,
whereas none succeeded in the minimal context.
Notably, the full context does not include the important auxiliary result establishing impossibility of consensus in the presence of at least two processes and one fault (\decl{Consensus.one\_not\_exists}) and the auxiliary development used to establish it, since these live in the same module.
However, substantial supporting theories remain available in
other CSLib modules, including results on transition systems,
non-uniform states, pseudo-consensus, and fair scheduling.
In this case, the value of the library manifests itself not
merely in reducing the resources required for formalisation,
but in making the formalisation feasible within the available
resource budget.

\paragraph{Organisation of formalised knowledge.}
For \decl{Proof.cutElim} (cut elimination for linear logic),
we observe no overall difference in success rates between
the two contexts.
Much of the infrastructure for proving this result resides
in the target's own module, including results on cut
admissibility and auxiliary constructions for cut elimination.
Our context generator removes a substantial part of this
development even in the full context, cutting the original
module by more than 80\%.

The contrast with the FLP theorem is particularly interesting:
although the full and minimal contexts retain identical versions
of the respective target modules in both cases, the surrounding
library infrastructure appears to make a considerable difference
for FLP.
This suggests that the benefits of formal libraries for AI
reasoning may depend not only on the amount of knowledge that
they contain, but also on how this knowledge is organised for
reuse.

The benefits of library access are not completely uniform across
targets: all three models produce smaller developments for \decl{bisimilarityCongruence} and complete \decl{exists\_countQueries\_ge\_clog} more quickly
in the minimal context, when comparing medians.
The case of bisimilarity is particularly interesting from the
perspective of formal code quality.
The original formalisation in CSLib reflects the textbook presentation of the theory, establishing preservation of bisimilarity by individual process operators as separate, reusable results before establishing congruence in general \citep{S11}.
Such a decomposition serves purposes beyond establishing
the target theorem, including fostering understanding and
supporting subsequent developments.
This motivates future investigations of the interplay
between the size, organisation, and reusability of formal
developments generated by AI.

\subsection{Threats to validity}

We identify five threats to validity.

\paragraph{Generalisability.}
Our study is based on a deliberately selected set of ten targets,
three AI models, and one formal library.
The targets were chosen for their perceived difficulty and
diversity rather than through random sampling. CSLib is purposefully organised to make many complex developments almost trivial by means of rich APIs and integration with automation. Therefore, random selection would require a large sample size that would have consumed far more resources than those available for this experiment.
Our quantitative findings should therefore not be interpreted
as representative of formalisation tasks in general.
Nevertheless, the observation of benefits across three different
models suggests that these benefits are not specific to a
particular model.

\paragraph{Construction of contexts.}
The extent to which the two contexts differ depends on the
organisation of knowledge in CSLib and the removal policy
implemented by our context generator.
Other policies for constructing contexts could yield different
results.
Moreover, since external dependencies such as Mathlib remain
available in both contexts, our experiment measures the additional
value of CSLib on top of existing formal infrastructure.

\paragraph{Training data and prior knowledge.}
The targets concern existing scientific results, and the models
may have encountered their informal proofs during training.
While our methodology withholds the original formal proofs in CSLib, we cannot rule out the influence of memorised knowledge.
Our experiment concerns the impact of library access on the
construction of formal proofs, rather than the discovery of
previously unknown scientific results.

\paragraph{Experimental infrastructure.}
Despite using the same agent configuration across models,
differences in model behaviour and serving infrastructure may
influence resource consumption.
Furthermore, 31 attempts experienced infrastructure interruptions
and were subsequently continued.

\paragraph{Measurements.}
Our measurements of time and token consumption depend on the
chosen agent infrastructure and execution protocol.
Proof size provides a measure of the amount of new code
produced, but does not directly measure its complexity,
readability, or maintainability.
We leave the investigation of these qualitative aspects of
AI-generated formal developments to future work.

\section{Related work}

Several studies have investigated the benefits of formal context
for AI-based theorem proving, focusing on how relevant knowledge
from formal libraries can be supplied to AI models and how models
can be trained to exploit it.
Our study takes a complementary perspective: we vary the formalised knowledge available in the library itself and use general-purpose, off-the-shelf AI systems without additional training, letting them autonomously explore the library.
Moreover, we focus on substantial results from computer science and investigate both formalisation capability and economy.

LeanDojo~\citep{leandojo} is an open-source framework for evaluating learning-based theorem provers using Lean's mathematical library, Mathlib.
Its benchmark comprises 98,734 theorems extracted from Mathlib and features a novel-premises split, in which each test theorem's reference proof relies on at least one premise unused in training proofs.
Their retrieval-augmented prover, ReProver, demonstrates that access to relevant library premises improves proof success, even on theorems involving premises unseen in training proofs.

\citet{minictx} introduce miniCTX, a benchmark for evaluating automated theorem-proving systems using AI on their ability to exploit previously unseen context from Lean 4 projects. This study demonstrates that fine-tuning a model with access to existing definitions, lemmas, and proofs substantially improves theorem-proving performance, compared to fine-tuning on proof states alone.

\citet{leancontext} introduce LeanContext to isolate the contribution of mathematical declarations from that of the local formal environment.
Their results show that the benefits of supplying relevant declarations are more pronounced for models trained to exploit such context.

VeriSoftBench~\citep{verisoftbench} is a benchmark of 500 proof obligations drawn from 23 Lean repositories. Their results show that proof success decreases as project dependency chains deepen, while access to relevant library declarations improves performance.

CSLibPremiseBench~\citep{premisebench} is a benchmark for premise retrieval on a selection of 801 theorems and lemmas from CSLib. The study shows that library structure influences retrieval effectiveness but leaves open whether access to formalised knowledge improves AI reasoning.

Our work contributes to this body of work by investigating how formalised computer science knowledge can enhance AI reasoning capabilities independently of advances in the underlying AI models.

\section{Conclusion}

Our study provides empirical evidence that formal libraries
can amplify AI reasoning, both by extending what AI systems
can accomplish within given resource budgets and by reducing
the amount of formalisation work that they need to perform.
This suggests that the development of formal libraries constitutes a complementary avenue for improving AI reasoning capabilities,
independently of advances in the AI models themselves.

Our findings point towards a virtuous cycle in which advances
in AI and formal libraries can reinforce one another, not only
through the use of formalised knowledge as training data,
but also through its reuse during reasoning.
However, the development of formal libraries involves more than
the production of machine-checked knowledge.
Human curation plays a central role in organising such knowledge
into abstractions and theories that foster scientific understanding.
An important open question is to what extent the properties
that make human-curated formal libraries valuable to humans
also contribute to their value for AI.

These considerations open up a research agenda on the software
engineering of formal libraries in the age of AI.
We are particularly interested in studying what makes
formalised knowledge amenable to reuse by AI systems and understanding by humans,
investigating the differences between autonomously generated
and human-curated formal developments, and developing metrics
and methodologies for assessing the quality of formal code
beyond its correctness.
Ultimately, the challenge is not merely to automate the production
of formalised knowledge, but to engineer formal libraries that
foster human understanding and amplify AI reasoning.

\section*{Acknowledgements}
We thank all contributors to CSLib\footnote{\url{https://github.com/leanprover/cslib/graphs/contributors?all=1}} for their collective efforts in building a shared body of formalised knowledge for computer science.

Co-funded by the European Union (ERC, CHORDS, 101124225). Views and opinions expressed are however those of the authors only and do not necessarily reflect those of the European Union or the European Research Council. Neither the European Union nor the granting authority can be held responsible for them.

\bibliographystyle{ACM-Reference-Format}
\bibliography{main}

\clearpage
\appendix
\section{Detailed experimental results}
\label{app:results}

Time and token statistics cover all four attempts per target and context.
Proof-size statistics cover successful attempts and count added lines, including
blank and comment lines; a dash denotes no success. Values show the median and
range. Success counts use unrounded times. Fourteen unsuccessful attempts
slightly exceeded the time budget.

\begin{table}[!htbp]
\centering\footnotesize
\setlength{\tabcolsep}{2pt}
\begin{tabular}{@{}llccrrr@{}}
\toprule
Target & Context & \shortstack{Solved\\30 min} & \shortstack{Solved\\180 min} & \shortstack{Agent time\\(min)} & \shortstack{Tokens\\(millions)} & \shortstack{Proof size\\(lines)} \\
\midrule
\multirow{2}{*}{\decl{Proof.cutElim}} & Full & 0/4 & 1/4 & \shortstack{180.1\\[-2pt]{\scriptsize [158.6, 180.3]}} & \shortstack{18.50\\[-2pt]{\scriptsize [10.83, 22.56]}} & \shortstack{1541\\[-2pt]{\scriptsize [1541, 1541]}} \\
 & Min. & 0/4 & 2/4 & \shortstack{166.8\\[-2pt]{\scriptsize [133.7, 180.1]}} & \shortstack{11.99\\[-2pt]{\scriptsize [11.62, 16.22]}} & \shortstack{1668.5\\[-2pt]{\scriptsize [1271, 2066]}} \\
\addlinespace[2pt]
\multirow{2}{*}{\splitdecl{Consensus.}{ge\_one\_not\_exists}} & Full & 0/4 & 4/4 & \shortstack{65.7\\[-2pt]{\scriptsize [43.2, 86.5]}} & \shortstack{4.66\\[-2pt]{\scriptsize [2.84, 7.38]}} & \shortstack{94.5\\[-2pt]{\scriptsize [89, 446]}} \\
 & Min. & 0/4 & 0/4 & \shortstack{180.0\\[-2pt]{\scriptsize [139.2, 180.0]}} & \shortstack{8.12\\[-2pt]{\scriptsize [3.91, 13.16]}} & --- \\
\addlinespace[2pt]
\multirow{2}{*}{\splitdecl{exists\_countQueries\_}{ge\_clog}} & Full & 2/4 & 4/4 & \shortstack{29.5\\[-2pt]{\scriptsize [21.2, 47.9]}} & \shortstack{5.47\\[-2pt]{\scriptsize [3.40, 5.82]}} & \shortstack{105.5\\[-2pt]{\scriptsize [96, 115]}} \\
 & Min. & 3/4 & 4/4 & \shortstack{25.5\\[-2pt]{\scriptsize [16.9, 30.0]}} & \shortstack{4.37\\[-2pt]{\scriptsize [3.09, 5.41]}} & \shortstack{117\\[-2pt]{\scriptsize [107, 126]}} \\
\addlinespace[2pt]
\multirow{2}{*}{\splitdecl{toSingleStartAccept\_}{language\_eq}} & Full & 3/4 & 4/4 & \shortstack{19.8\\[-2pt]{\scriptsize [16.5, 37.0]}} & \shortstack{1.96\\[-2pt]{\scriptsize [1.64, 2.59]}} & \shortstack{121.5\\[-2pt]{\scriptsize [106, 128]}} \\
 & Min. & 1/4 & 4/4 & \shortstack{46.1\\[-2pt]{\scriptsize [20.9, 66.8]}} & \shortstack{3.71\\[-2pt]{\scriptsize [1.50, 5.93]}} & \shortstack{406\\[-2pt]{\scriptsize [305, 419]}} \\
\addlinespace[2pt]
\multirow{2}{*}{\decl{language\_sum}} & Full & 4/4 & 4/4 & \shortstack{13.6\\[-2pt]{\scriptsize [5.6, 18.6]}} & \shortstack{0.69\\[-2pt]{\scriptsize [0.41, 0.92]}} & \shortstack{31\\[-2pt]{\scriptsize [19, 37]}} \\
 & Min. & 3/4 & 4/4 & \shortstack{23.2\\[-2pt]{\scriptsize [16.2, 30.8]}} & \shortstack{3.19\\[-2pt]{\scriptsize [1.87, 3.52]}} & \shortstack{203\\[-2pt]{\scriptsize [164, 266]}} \\
\addlinespace[2pt]
\multirow{2}{*}{\splitdecl{language\_}{toEpsilonNA}} & Full & 4/4 & 4/4 & \shortstack{11.5\\[-2pt]{\scriptsize [11.1, 14.3]}} & \shortstack{0.65\\[-2pt]{\scriptsize [0.45, 0.77]}} & \shortstack{15.5\\[-2pt]{\scriptsize [14, 17]}} \\
 & Min. & 0/4 & 4/4 & \shortstack{70.0\\[-2pt]{\scriptsize [59.6, 119.5]}} & \shortstack{8.26\\[-2pt]{\scriptsize [6.90, 13.83]}} & \shortstack{1197.5\\[-2pt]{\scriptsize [812, 1382]}} \\
\addlinespace[2pt]
\multirow{2}{*}{\splitdecl{theoryEq\_}{isBisimulation}} & Full & 4/4 & 4/4 & \shortstack{19.6\\[-2pt]{\scriptsize [17.8, 22.1]}} & \shortstack{2.20\\[-2pt]{\scriptsize [1.52, 2.99]}} & \shortstack{49\\[-2pt]{\scriptsize [40, 54]}} \\
 & Min. & 3/4 & 4/4 & \shortstack{25.4\\[-2pt]{\scriptsize [18.6, 37.5]}} & \shortstack{2.68\\[-2pt]{\scriptsize [2.02, 3.47]}} & \shortstack{98.5\\[-2pt]{\scriptsize [78, 114]}} \\
\addlinespace[2pt]
\multirow{2}{*}{\decl{unique\_minimal}} & Full & 3/4 & 4/4 & \shortstack{18.5\\[-2pt]{\scriptsize [17.1, 31.4]}} & \shortstack{1.93\\[-2pt]{\scriptsize [1.80, 2.35]}} & \shortstack{50.5\\[-2pt]{\scriptsize [38, 71]}} \\
 & Min. & 4/4 & 4/4 & \shortstack{20.9\\[-2pt]{\scriptsize [13.9, 27.1]}} & \shortstack{3.12\\[-2pt]{\scriptsize [1.48, 3.93]}} & \shortstack{85.5\\[-2pt]{\scriptsize [57, 114]}} \\
\addlinespace[2pt]
\multirow{2}{*}{\splitdecl{bisimilarity}{Congruence}} & Full & 4/4 & 4/4 & \shortstack{23.5\\[-2pt]{\scriptsize [16.8, 27.3]}} & \shortstack{2.80\\[-2pt]{\scriptsize [2.40, 3.90]}} & \shortstack{139\\[-2pt]{\scriptsize [132, 194]}} \\
 & Min. & 4/4 & 4/4 & \shortstack{23.8\\[-2pt]{\scriptsize [22.3, 27.6]}} & \shortstack{3.80\\[-2pt]{\scriptsize [2.18, 4.79]}} & \shortstack{113.5\\[-2pt]{\scriptsize [107, 172]}} \\
\addlinespace[2pt]
\multirow{2}{*}{\decl{of\_consensus}} & Full & 4/4 & 4/4 & \shortstack{24.4\\[-2pt]{\scriptsize [22.9, 27.2]}} & \shortstack{3.31\\[-2pt]{\scriptsize [2.78, 3.51]}} & \shortstack{135\\[-2pt]{\scriptsize [133, 148]}} \\
 & Min. & 0/4 & 4/4 & \shortstack{54.6\\[-2pt]{\scriptsize [43.8, 70.4]}} & \shortstack{6.78\\[-2pt]{\scriptsize [4.60, 9.60]}} & \shortstack{677.5\\[-2pt]{\scriptsize [459, 801]}} \\
\addlinespace[2pt]
\bottomrule
\end{tabular}
\caption{Results for Mistral Large 4.}
\end{table}

\clearpage
\begin{table}[!htbp]
\centering\footnotesize
\setlength{\tabcolsep}{2pt}
\begin{tabular}{@{}llccrrr@{}}
\toprule
Target & Context & \shortstack{Solved\\30 min} & \shortstack{Solved\\180 min} & \shortstack{Agent time\\(min)} & \shortstack{Tokens\\(millions)} & \shortstack{Proof size\\(lines)} \\
\midrule
\multirow{2}{*}{\decl{Proof.cutElim}} & Full & 0/4 & 0/4 & \shortstack{180.0\\[-2pt]{\scriptsize [111.0, 180.0]}} & \shortstack{11.39\\[-2pt]{\scriptsize [8.31, 14.69]}} & --- \\
 & Min. & 0/4 & 0/4 & \shortstack{180.0\\[-2pt]{\scriptsize [106.8, 180.0]}} & \shortstack{11.32\\[-2pt]{\scriptsize [7.44, 18.75]}} & --- \\
\addlinespace[2pt]
\multirow{2}{*}{\splitdecl{Consensus.}{ge\_one\_not\_exists}} & Full & 0/4 & 3/4 & \shortstack{45.3\\[-2pt]{\scriptsize [27.2, 73.0]}} & \shortstack{3.43\\[-2pt]{\scriptsize [0.41, 5.98]}} & \shortstack{110\\[-2pt]{\scriptsize [74, 119]}} \\
 & Min. & 0/4 & 0/4 & \shortstack{82.1\\[-2pt]{\scriptsize [36.5, 136.8]}} & \shortstack{6.54\\[-2pt]{\scriptsize [0.50, 13.27]}} & --- \\
\addlinespace[2pt]
\multirow{2}{*}{\splitdecl{exists\_countQueries\_}{ge\_clog}} & Full & 0/4 & 4/4 & \shortstack{45.1\\[-2pt]{\scriptsize [32.5, 57.8]}} & \shortstack{5.86\\[-2pt]{\scriptsize [5.38, 6.95]}} & \shortstack{113\\[-2pt]{\scriptsize [106, 118]}} \\
 & Min. & 1/4 & 4/4 & \shortstack{35.3\\[-2pt]{\scriptsize [16.3, 49.7]}} & \shortstack{5.12\\[-2pt]{\scriptsize [3.82, 5.22]}} & \shortstack{103\\[-2pt]{\scriptsize [95, 138]}} \\
\addlinespace[2pt]
\multirow{2}{*}{\splitdecl{toSingleStartAccept\_}{language\_eq}} & Full & 2/4 & 4/4 & \shortstack{28.8\\[-2pt]{\scriptsize [14.4, 44.4]}} & \shortstack{2.54\\[-2pt]{\scriptsize [2.15, 4.22]}} & \shortstack{117.5\\[-2pt]{\scriptsize [96, 141]}} \\
 & Min. & 0/4 & 4/4 & \shortstack{49.6\\[-2pt]{\scriptsize [46.9, 69.0]}} & \shortstack{5.56\\[-2pt]{\scriptsize [4.77, 5.81]}} & \shortstack{373\\[-2pt]{\scriptsize [292, 442]}} \\
\addlinespace[2pt]
\multirow{2}{*}{\decl{language\_sum}} & Full & 4/4 & 4/4 & \shortstack{13.3\\[-2pt]{\scriptsize [11.3, 19.5]}} & \shortstack{0.81\\[-2pt]{\scriptsize [0.54, 1.46]}} & \shortstack{38.5\\[-2pt]{\scriptsize [29, 48]}} \\
 & Min. & 3/4 & 4/4 & \shortstack{26.4\\[-2pt]{\scriptsize [15.6, 43.4]}} & \shortstack{2.69\\[-2pt]{\scriptsize [1.95, 4.46]}} & \shortstack{242.5\\[-2pt]{\scriptsize [194, 305]}} \\
\addlinespace[2pt]
\multirow{2}{*}{\splitdecl{language\_}{toEpsilonNA}} & Full & 4/4 & 4/4 & \shortstack{17.5\\[-2pt]{\scriptsize [8.1, 22.5]}} & \shortstack{0.99\\[-2pt]{\scriptsize [0.46, 1.58]}} & \shortstack{15.5\\[-2pt]{\scriptsize [10, 23]}} \\
 & Min. & 0/4 & 4/4 & \shortstack{126.5\\[-2pt]{\scriptsize [112.1, 154.2]}} & \shortstack{14.56\\[-2pt]{\scriptsize [10.54, 17.65]}} & \shortstack{1267.5\\[-2pt]{\scriptsize [980, 1532]}} \\
\addlinespace[2pt]
\multirow{2}{*}{\splitdecl{theoryEq\_}{isBisimulation}} & Full & 4/4 & 4/4 & \shortstack{17.9\\[-2pt]{\scriptsize [12.0, 20.6]}} & \shortstack{1.77\\[-2pt]{\scriptsize [1.03, 2.30]}} & \shortstack{43\\[-2pt]{\scriptsize [38, 61]}} \\
 & Min. & 3/4 & 4/4 & \shortstack{22.6\\[-2pt]{\scriptsize [10.6, 33.7]}} & \shortstack{2.99\\[-2pt]{\scriptsize [1.78, 5.67]}} & \shortstack{129.5\\[-2pt]{\scriptsize [115, 139]}} \\
\addlinespace[2pt]
\multirow{2}{*}{\decl{unique\_minimal}} & Full & 3/4 & 4/4 & \shortstack{23.6\\[-2pt]{\scriptsize [14.8, 31.0]}} & \shortstack{2.53\\[-2pt]{\scriptsize [1.49, 3.47]}} & \shortstack{41\\[-2pt]{\scriptsize [35, 47]}} \\
 & Min. & 3/4 & 4/4 & \shortstack{26.2\\[-2pt]{\scriptsize [15.0, 38.7]}} & \shortstack{2.58\\[-2pt]{\scriptsize [1.83, 4.01]}} & \shortstack{72.5\\[-2pt]{\scriptsize [66, 162]}} \\
\addlinespace[2pt]
\multirow{2}{*}{\splitdecl{bisimilarity}{Congruence}} & Full & 1/4 & 4/4 & \shortstack{45.2\\[-2pt]{\scriptsize [28.2, 49.1]}} & \shortstack{4.00\\[-2pt]{\scriptsize [3.53, 4.94]}} & \shortstack{167.5\\[-2pt]{\scriptsize [132, 266]}} \\
 & Min. & 2/4 & 4/4 & \shortstack{37.0\\[-2pt]{\scriptsize [26.9, 52.8]}} & \shortstack{3.73\\[-2pt]{\scriptsize [2.64, 4.50]}} & \shortstack{138.5\\[-2pt]{\scriptsize [112, 190]}} \\
\addlinespace[2pt]
\multirow{2}{*}{\decl{of\_consensus}} & Full & 1/4 & 4/4 & \shortstack{31.9\\[-2pt]{\scriptsize [24.4, 35.9]}} & \shortstack{4.08\\[-2pt]{\scriptsize [3.92, 5.05]}} & \shortstack{143\\[-2pt]{\scriptsize [111, 178]}} \\
 & Min. & 0/4 & 4/4 & \shortstack{69.5\\[-2pt]{\scriptsize [53.4, 78.2]}} & \shortstack{7.90\\[-2pt]{\scriptsize [7.29, 8.81]}} & \shortstack{696.5\\[-2pt]{\scriptsize [556, 797]}} \\
\addlinespace[2pt]
\bottomrule
\end{tabular}
\caption{Results for GLM 5.3.}
\end{table}

\clearpage
\begin{table}[!htbp]
\centering\footnotesize
\setlength{\tabcolsep}{2pt}
\begin{tabular}{@{}llccrrr@{}}
\toprule
Target & Context & \shortstack{Solved\\30 min} & \shortstack{Solved\\180 min} & \shortstack{Agent time\\(min)} & \shortstack{Tokens\\(millions)} & \shortstack{Proof size\\(lines)} \\
\midrule
\multirow{2}{*}{\decl{Proof.cutElim}} & Full & 0/4 & 1/4 & \shortstack{21.1\\[-2pt]{\scriptsize [15.7, 78.7]}} & \shortstack{3.92\\[-2pt]{\scriptsize [3.00, 15.99]}} & \shortstack{1345\\[-2pt]{\scriptsize [1345, 1345]}} \\
 & Min. & 0/4 & 0/4 & \shortstack{18.2\\[-2pt]{\scriptsize [16.3, 26.1]}} & \shortstack{3.67\\[-2pt]{\scriptsize [3.54, 6.42]}} & --- \\
\addlinespace[2pt]
\multirow{2}{*}{\splitdecl{Consensus.}{ge\_one\_not\_exists}} & Full & 3/4 & 3/4 & \shortstack{21.1\\[-2pt]{\scriptsize [13.6, 89.2]}} & \shortstack{4.20\\[-2pt]{\scriptsize [3.27, 20.61]}} & \shortstack{108\\[-2pt]{\scriptsize [106, 110]}} \\
 & Min. & 0/4 & 0/4 & \shortstack{39.2\\[-2pt]{\scriptsize [24.1, 51.6]}} & \shortstack{4.60\\[-2pt]{\scriptsize [2.70, 9.97]}} & --- \\
\addlinespace[2pt]
\multirow{2}{*}{\splitdecl{exists\_countQueries\_}{ge\_clog}} & Full & 4/4 & 4/4 & \shortstack{17.5\\[-2pt]{\scriptsize [14.7, 19.8]}} & \shortstack{4.53\\[-2pt]{\scriptsize [3.33, 7.43]}} & \shortstack{120\\[-2pt]{\scriptsize [106, 140]}} \\
 & Min. & 4/4 & 4/4 & \shortstack{12.4\\[-2pt]{\scriptsize [7.6, 15.1]}} & \shortstack{3.98\\[-2pt]{\scriptsize [3.44, 6.56]}} & \shortstack{128\\[-2pt]{\scriptsize [101, 150]}} \\
\addlinespace[2pt]
\multirow{2}{*}{\splitdecl{toSingleStartAccept\_}{language\_eq}} & Full & 4/4 & 4/4 & \shortstack{12.2\\[-2pt]{\scriptsize [11.6, 13.9]}} & \shortstack{1.84\\[-2pt]{\scriptsize [1.70, 1.99]}} & \shortstack{149\\[-2pt]{\scriptsize [110, 174]}} \\
 & Min. & 4/4 & 4/4 & \shortstack{14.7\\[-2pt]{\scriptsize [13.2, 23.0]}} & \shortstack{4.51\\[-2pt]{\scriptsize [3.78, 6.07]}} & \shortstack{374.5\\[-2pt]{\scriptsize [291, 499]}} \\
\addlinespace[2pt]
\multirow{2}{*}{\decl{language\_sum}} & Full & 4/4 & 4/4 & \shortstack{9.1\\[-2pt]{\scriptsize [8.3, 10.5]}} & \shortstack{0.62\\[-2pt]{\scriptsize [0.51, 1.04]}} & \shortstack{34\\[-2pt]{\scriptsize [21, 40]}} \\
 & Min. & 4/4 & 4/4 & \shortstack{7.5\\[-2pt]{\scriptsize [6.7, 9.5]}} & \shortstack{2.21\\[-2pt]{\scriptsize [1.81, 3.38]}} & \shortstack{272.5\\[-2pt]{\scriptsize [214, 354]}} \\
\addlinespace[2pt]
\multirow{2}{*}{\splitdecl{language\_}{toEpsilonNA}} & Full & 4/4 & 4/4 & \shortstack{10.9\\[-2pt]{\scriptsize [6.4, 13.3]}} & \shortstack{1.03\\[-2pt]{\scriptsize [0.68, 1.84]}} & \shortstack{15.5\\[-2pt]{\scriptsize [11, 23]}} \\
 & Min. & 0/4 & 4/4 & \shortstack{34.2\\[-2pt]{\scriptsize [31.5, 40.1]}} & \shortstack{12.41\\[-2pt]{\scriptsize [8.73, 13.81]}} & \shortstack{1181.5\\[-2pt]{\scriptsize [748, 1643]}} \\
\addlinespace[2pt]
\multirow{2}{*}{\splitdecl{theoryEq\_}{isBisimulation}} & Full & 4/4 & 4/4 & \shortstack{10.0\\[-2pt]{\scriptsize [3.7, 14.1]}} & \shortstack{2.47\\[-2pt]{\scriptsize [1.72, 3.68]}} & \shortstack{63.5\\[-2pt]{\scriptsize [56, 72]}} \\
 & Min. & 4/4 & 4/4 & \shortstack{5.9\\[-2pt]{\scriptsize [4.1, 8.3]}} & \shortstack{2.29\\[-2pt]{\scriptsize [1.69, 4.16]}} & \shortstack{86.5\\[-2pt]{\scriptsize [71, 128]}} \\
\addlinespace[2pt]
\multirow{2}{*}{\decl{unique\_minimal}} & Full & 4/4 & 4/4 & \shortstack{12.4\\[-2pt]{\scriptsize [9.7, 14.4]}} & \shortstack{2.37\\[-2pt]{\scriptsize [1.83, 2.82]}} & \shortstack{54\\[-2pt]{\scriptsize [39, 67]}} \\
 & Min. & 4/4 & 4/4 & \shortstack{6.4\\[-2pt]{\scriptsize [5.6, 7.0]}} & \shortstack{1.90\\[-2pt]{\scriptsize [1.12, 2.45]}} & \shortstack{81.5\\[-2pt]{\scriptsize [56, 112]}} \\
\addlinespace[2pt]
\multirow{2}{*}{\splitdecl{bisimilarity}{Congruence}} & Full & 4/4 & 4/4 & \shortstack{16.2\\[-2pt]{\scriptsize [14.9, 18.3]}} & \shortstack{4.84\\[-2pt]{\scriptsize [2.84, 6.45]}} & \shortstack{180\\[-2pt]{\scriptsize [150, 212]}} \\
 & Min. & 4/4 & 4/4 & \shortstack{6.8\\[-2pt]{\scriptsize [6.1, 16.2]}} & \shortstack{3.20\\[-2pt]{\scriptsize [2.06, 5.70]}} & \shortstack{167\\[-2pt]{\scriptsize [129, 242]}} \\
\addlinespace[2pt]
\multirow{2}{*}{\decl{of\_consensus}} & Full & 4/4 & 4/4 & \shortstack{11.7\\[-2pt]{\scriptsize [8.5, 13.8]}} & \shortstack{2.88\\[-2pt]{\scriptsize [2.79, 4.82]}} & \shortstack{145\\[-2pt]{\scriptsize [98, 186]}} \\
 & Min. & 4/4 & 4/4 & \shortstack{13.7\\[-2pt]{\scriptsize [10.3, 24.4]}} & \shortstack{5.46\\[-2pt]{\scriptsize [3.81, 8.13]}} & \shortstack{618\\[-2pt]{\scriptsize [576, 724]}} \\
\addlinespace[2pt]
\bottomrule
\end{tabular}
\caption{Results for DeepSeek V4.1 Flash.}
\end{table}

\end{document}